\documentclass[journal]{IEEEtran}
\usepackage{cite}
\usepackage{amsmath,amssymb}
\usepackage{graphicx}
\usepackage{booktabs}
\usepackage{multirow}
\usepackage{xcolor}
\usepackage{tikz}
\usetikzlibrary{positioning,arrows.meta,fit,calc}
\usepackage{pgfplots}
\pgfplotsset{compat=1.17}
\usepgfplotslibrary{groupplots}
\usepackage{balance}

\definecolor{cA}{RGB}{31,119,180}
\definecolor{cB}{RGB}{214,39,40}
\definecolor{cC}{RGB}{44,160,44}
\definecolor{cD}{RGB}{255,127,14}
\definecolor{cG}{RGB}{110,110,110}
\newcommand{\pp}{\,pp}

\begin{document}

\title{When Better Models Play Worse: Investigating Model
Accuracy, Placement, and Search Effort in Competitive
Pok\'emon Search Agents}

\author{
S M Abdulla Al Mamun$^{1}$, Mohd. Ruhul Ameen$^{2}$, 
and Akif Islam$^{3}$\\[4pt]
\small
$^{1}$Department of Computer Science, 
The University of Manchester, United Kingdom\\
$^{2}$Department of Computer Science and Engineering, 
Varendra University, Bangladesh\\
$^{3}$Department of Computer Science and Engineering, 
University of Rajshahi, Bangladesh\\[4pt]
\small
$^{1}$abdulla5akash@gmail.com, 
$^{2}$ruhul@vu.ac.bd, 
$^{3}$iamakifislam@gmail.com
}

\maketitle

\begin{abstract}
Search agents for timed games are often built by choosing components that look better in isolation: a model with higher held-out accuracy, a faster simulator that completes more iterations, or a solver that returns a tighter equilibrium. We test whether these proxies predict playing strength in a search agent for competitive Pok\'emon, a stochastic game with simultaneous moves and hidden team configurations. The agent maintains a belief over the opponent's hidden sets, searches a tree over public histories under a fixed time per move, and uses learned models as root prior, in-tree player model and leaf evaluator. Its per-tier versions reached the top~500 of seven Generation~9 singles ladders and sustained that level in three. Across 34 recorded model interventions and 8,458 completed controlled games, the clearest determinant of strength was where a model was used, not how accurate it was. The same behaviour model added 9.8 percentage points (pp) [+5.4, +14.1] as a root prior at unchanged search size and 3.8\pp{} [$-0.6$, +8.1] inside the tree. No same-role replacement selected by offline metrics produced a detectable gain; the largest such replacement lost 28.0\pp{} on replication, and a replay audit showed that most of its offline advantage came from information unavailable at decision time. A pre-specified budget experiment spanning 751 to 60,767 median iterations estimated +0.59\pp{} per doubling [$-0.16$, +1.34]. In doubles team preview, an exactly solved payoff matrix assigned identical values to different reserve choices. The evidence comes from one agent family and mostly one opponent family; it supports evaluating learned components in their deployed role, at the deployed budget, with decision-time information.
\end{abstract}

\begin{IEEEkeywords}
Monte Carlo tree search, imperfect information, learned evaluation, game-playing agents, Pok\'emon, evaluation methodology
\end{IEEEkeywords}

\section{Introduction}

\IEEEPARstart{A}{} developer improving a search agent rarely tests every change in full games. Instead, a candidate leaf evaluator is accepted because its area under the ROC curve (AUC) on held-out replays is higher, a behaviour model because its move-prediction accuracy is higher, or a simulator because it completes more iterations per second. These proxies are cheap and repeatable. Whether they predict the quantity that matters, the agent's win rate at its deployed time budget, is an empirical question.

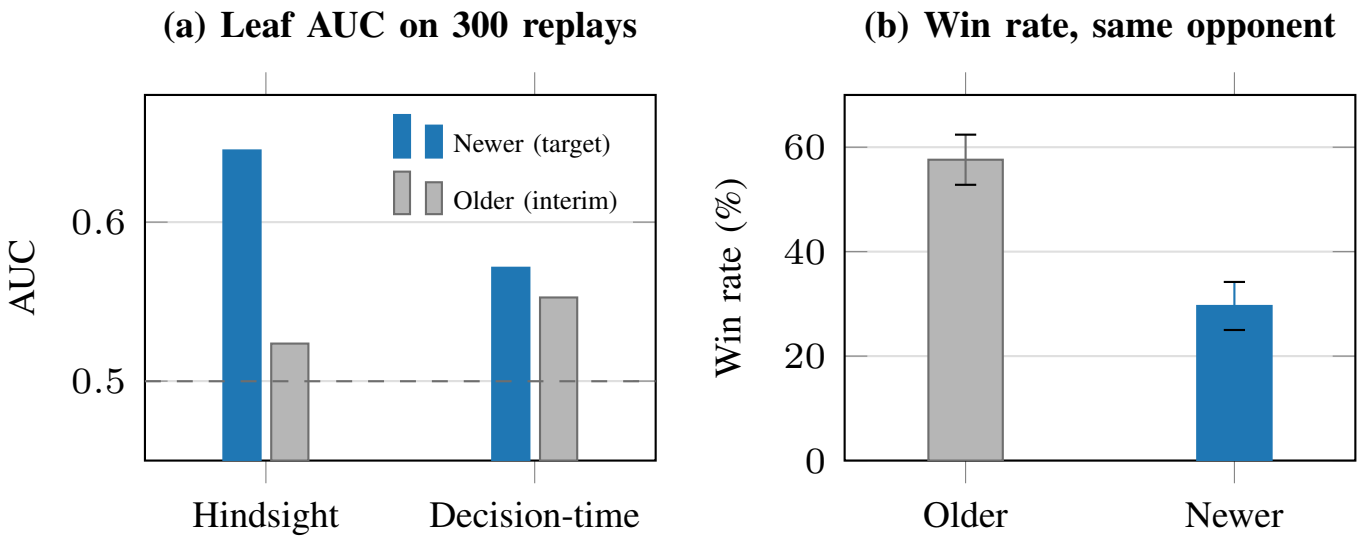
\begin{figure}[t]
\centering
\begin{tikzpicture}
\begin{groupplot}[group style={group size=2 by 1, horizontal sep=1.25cm},
  width=0.56\columnwidth, height=4.0cm, ybar, ymajorgrids, grid style={gray!25},
  tick label style={font=\scriptsize}, label style={font=\scriptsize},
  title style={font=\scriptsize\bfseries}, enlarge x limits=0.45]
\nextgroupplot[title={(a) Leaf AUC on 300 replays}, ylabel={AUC}, ymin=0.45, ymax=0.68,
  symbolic x coords={Hindsight,Decision-time}, xtick=data, bar width=7pt,
  legend style={font=\tiny, at={(0.98,0.98)}, anchor=north east, draw=none, fill=none}, legend cell align=left]
\addplot[fill=cA, draw=cA] coordinates {(Hindsight,0.6451) (Decision-time,0.5713)};
\addplot[fill=cG!50, draw=cG] coordinates {(Hindsight,0.5236) (Decision-time,0.5526)};
\legend{Newer (target),Older (interim)}
\draw[dashed, cG] (rel axis cs:0,0.217) -- (rel axis cs:1,0.217);
\nextgroupplot[title={(b) Win rate, same opponent}, ylabel={Win rate (\%)}, ymin=0, ymax=70,
  symbolic x coords={Older,Newer}, xtick={Older,Newer}, bar width=14pt, bar shift=0pt]
\addplot[fill=cG!50, draw=cG, error bars/.cd, y dir=both, y explicit] coordinates {(Older,57.6) +- (0,4.8)};
\addplot[fill=cA, draw=cA, error bars/.cd, y dir=both, y explicit] coordinates {(Newer,29.6) +- (0,4.6)};
\end{groupplot}
\end{tikzpicture}
\caption{The problem in one comparison (Gen~4 OU). (a) The newer leaf evaluator's offline advantage holds when it sees every reveal from the whole game (hindsight) but nearly vanishes with decision-time reveals; dashed line: chance. (b) The agent using the newer model bundle wins 28.0\pp{} less [$-34.5$, $-21.1$] in a 386-game-per-arm replication. Bars in (b) are 95\% Wilson intervals (drawn symmetric for display; exact: [52.6, 62.4] and [25.2, 34.3]).}
\label{fig:intro}
\end{figure}

Consider two leaf evaluators for the same agent (Fig.~\ref{fig:intro}). Scored on 300 held-out replays with every species and move revealed during the game, the newer evaluator ranks winning positions far better (AUC 0.645 versus 0.524). An agent built with the newer models, however, wins 29.6\% of games against a fixed opponent, whereas the agent with the older models wins 57.6\%. Restricting each evaluator to what had been revealed \emph{at the time of the position} shrinks the newer model's AUC advantage from 0.122 to 0.019. The selection metric rewarded information the search will never have.

This gap matters because a timed search agent spends a fixed budget. A more accurate model can be slower; a model that helps in one role can hurt in another; a faster engine can count a different unit of work. If proxies are trusted, development can repeatedly select changes that weaken the deployed agent while every offline number improves.

Prior work shows that this can happen. Gelly and Silver found that a stronger simulation policy need not make a stronger Monte Carlo tree search (MCTS) player~\cite{gelly07}, and search--knowledge studies show diminishing returns to deeper search~\cite{junghanns97,jones21}. Pok\'emon agents now span offline reinforcement learning~\cite{metamon}, language-model minimax~\cite{pokechamp}, MCTS over sampled states~\cite{foulplay} and equilibrium search in doubles~\cite{pokaitrainer}. These studies report whole-agent strength. They do not measure, within one fixed-time agent, how component accuracy, component placement and search work separately relate to game outcomes.

We conduct that measurement. We study one agent family and treat its learned models as interchangeable parts that can occupy four roles: acting policy, root prior, in-tree player model and leaf evaluator. We vary model accuracy, placement, width and decision budget in controlled games, re-analyse every recorded model intervention, audit what the offline metrics measure, and examine an equilibrium-planning case in doubles team preview.

\textbf{Contribution.} The central finding is that in this agent, \emph{the role in which a learned model is used, and the information it receives, predicted playing strength better than its offline accuracy or the amount of search it permitted.} Supporting evidence:
\begin{itemize}
\item Placement changed strength: one behaviour model added 9.8\pp{} as a root prior at unchanged search size, and role changes produced 10 of 12 detectable ledger effects (Section~\ref{sec:placement}).
\item Offline improvement did not: none of 16 same-role replacements produced a detectable gain, and a four-width experiment found no width effect (Section~\ref{sec:accuracy}).
\item The largest offline-selected loss replicated ($-28.0$\pp) at similar search size, and its offline advantage was largely hindsight (Section~\ref{sec:hindsight}).
\item Search work was a weak predictor: an 80-fold range of iterations produced a small, uncertain slope (Section~\ref{sec:budget}).
\item An equilibrium solver could not recover a distinction its payoff model did not encode (Section~\ref{sec:preview}).
\end{itemize}
Section~\ref{sec:ladder} first establishes that the agent is a competitive testbed rather than a toy.

\section{Related Work and Research Position}

\textbf{Accuracy of a component versus strength of a search.} Gelly and Silver showed that a better standalone simulation policy can produce a weaker UCT player~\cite{gelly07}; simulation balancing then optimised rollout policies for the search outcome rather than for move prediction~\cite{silver09balance}. AlphaGo-style systems use separate learned roles for prior, rollout and value~\cite{alphago,alphazero}. Maia-2 separates predicting human moves from playing well~\cite{maia2}, and piKL regularises search toward a human model~\cite{pikl}. These works establish that accuracy and usefulness can diverge. They do not measure, under a wall-clock budget, how the same model's effect changes with its role, nor whether an offline metric used for selection is inflated by information unavailable at decision time.

\textbf{Search effort and returns.} Diminishing returns to search are long documented~\cite{junghanns97}; Jones trades training against test-time compute~\cite{jones21}; lookahead pathology shows that more UCT search can worsen decisions in synthetic games~\cite{nguyen22}; Hamrick et al.\ find shallow planning often suffices~\cite{hamrick21}. In Pok\'emon doubles, PokaiTrainer reports that increasing expansion budget alone saturates while search shape matters~\cite{pokaitrainer}. These results motivate measuring budget within a fixed procedure and separately from comparisons between procedures, whose iteration counters are not common units.

\textbf{Competitive Pok\'emon agents.} Metamon trains transformer policies offline on reconstructed human trajectories~\cite{metamon}; PokeLLMon and Pok\'eChamp use language models directly or inside minimax~\cite{pokellmon,pokechamp}; Foul Play runs MCTS over sampled hidden states~\cite{foulplay} and won the Gen~9 OU track of the Pok\'eAgent Challenge~\cite{pokeagent}; Sarantinos reports a peak rank in random battles~\cite{sarantinos22}; VGC-Bench studies generalisation across team sets~\cite{vgcbench}. These papers evaluate complete systems. Component-level interventions inside one deployed agent are not reported.

\textbf{Empirical games.} Empirical game-theoretic analysis separates estimating payoffs from solving the estimated game~\cite{wellman06,egta25}, and the optimiser's curse warns that selecting among noisy estimates creates disappointment~\cite{smith06}. PokaiTrainer already solves team preview as a $90\times 90$ matrix with selection-conditioned values~\cite{pokaitrainer}.

Table~\ref{tab:position} summarises the position. \emph{Existing work establishes that component accuracy and search strength can diverge in perfect-information Go, and that Pok\'emon agents can reach high ladder ratings. It does not establish, in a time-budgeted imperfect-information agent, whether offline accuracy, model placement or search work predicts game outcomes. We address this by controlled interventions on one deployed agent family, evaluated by win rate with team-clustered uncertainty.}

\begin{table}[t]
\caption{Closest prior studies and what this paper adds. Entries describe each study's design, not a strength ranking.}
\label{tab:position}
\centering\scriptsize
\setlength{\tabcolsep}{2.5pt}
\begin{tabular}{@{}p{1.55cm}p{1.35cm}p{2.25cm}p{2.5cm}@{}}
\toprule
Study & Domain & What is varied & Outcome / coverage\\
\midrule
Gelly \& Silver~\cite{gelly07} & 9$\times$9 Go & Simulation policy & Standalone vs.\ in-search strength; perfect information\\
Jones~\cite{jones21} & Hex & Train vs.\ test compute & Scaling curves; no hidden state\\
PokaiTrainer~\cite{pokaitrainer} & VGC doubles & Expansion budget, search shape & Saturation of budget alone; ladder sets\\
Metamon~\cite{metamon} & Gens 1--4 singles & Offline RL policy & Ladder strength; no explicit search\\
Foul Play~\cite{foulplay,pokeagent} & Gen 9 OU & --- & Competition result; no component study\\
\midrule
\textbf{This paper} & Singles (Gens 1--9), VGC & Model role, accuracy, width, budget, payoff source, solver & Win rate in controlled arenas and ledger; offline-metric audit\\
\bottomrule
\end{tabular}
\end{table}

\section{The Agent and the Roles of Its Models}

\begin{figure*}[t]
\centering
\begin{tikzpicture}[font=\scriptsize, node distance=7mm,
  box/.style={draw, rounded corners=2pt, align=center, minimum height=11mm, inner sep=2.5pt, fill=white, text width=2.05cm},
  role/.style={draw=cA, fill=cA!8, rounded corners=2pt, align=center, inner sep=2pt, text width=2.3cm, minimum height=8mm},
  exp/.style={draw=cB, fill=cB!7, align=center, inner sep=1.5pt, font=\tiny, text width=2.2cm},
  arr/.style={-{Stealth[length=1.8mm]}, thick},
  lab/.style={font=\tiny, above, align=center}]
\node[box] (obs) {Public history $h_t$,\\own team,\\legal request};
\node[box, right=of obs] (bel) {Belief over hidden\\sets (candidate-\\set bank)};
\node[box, right=of bel] (smp) {$K{=}6$ sampled\\complete states,\\legality-checked};
\node[box, right=9mm of smp, text width=2.7cm, minimum height=14mm] (tree) {\textbf{Shared tree over public histories}\\horizon 6 turns,\\$N(T)$ iterations in $T$ s};
\node[box, right=9mm of tree] (gate) {Override gate\\Eq.~(1) on\\$\hat Q(a)-\hat Q(a_0)$};
\node[box, right=of gate, text width=1.6cm] (act) {Action\\$\rightarrow$ game\\result $W$};
\draw[arr] (obs) -- node[lab]{reveals} (bel);
\draw[arr] (bel) -- node[lab]{weighted\\sets} (smp);
\draw[arr] (smp) -- node[lab]{simulator\\states} (tree);
\draw[arr] (tree) -- node[lab]{$\hat Q,\hat\sigma$ per\\root action} (gate);
\draw[arr] (gate) -- (act);
\node[role, below=9mm of tree.south west, anchor=north east, xshift=-1mm] (prior) {Root prior $\pi(a\,|\,h_t)$\\1 call / decision};
\node[role, below=9mm of tree.south, anchor=north] (rho) {In-tree player model\\$\rho(a\,|\,s)$: $\kappa N$ calls};
\node[role, below=9mm of tree.south east, anchor=north west, xshift=1mm] (val) {Leaf value $V(s)$\\$\approx N$ calls};
\node[role, right=6mm of val] (actor) {Acting policy\\(no search): 1 call};
\draw[arr, cA] (prior.north) -- ++(0,4mm) -| ([xshift=-9mm]tree.south);
\draw[arr, cA] (rho.north) -- (tree.south);
\draw[arr, cA] (val.north) -- ++(0,4mm) -| ([xshift=9mm]tree.south);
\draw[arr, cA, dashed] (actor.north) |- node[pos=0.25, right, font=\tiny, text=cA]{replaces search} (gate.south);
\node[exp, below=2mm of prior] (e2) {E2: same model at root vs.\ in tree};
\node[exp, below=2mm of rho] (e1) {E1: width of $\rho$ $\times$ budget $T$};
\node[exp, below=2mm of val] (e5) {E5: reveals given to $V$; R1/R2: whole bundle};
\node[exp, below=2mm of actor] (led) {Ledger: role changes vs.\ same-role replacements};
\node[exp, left=8mm of prior, text width=2.3cm] (pv) {VGC preview: matrix of turn-one $V$ over 90 orders, solved by RM or regularised};
\node[exp, above=2mm of tree, text width=2.7cm] (ns) {Native search / port: different tree procedure, same budget};
\end{tikzpicture}
\caption{Decision pipeline (black), the four roles a learned model can occupy (blue) with inference calls per decision, and the component each experiment changes (red). Root and acting-policy inference are paid once per decision; in-tree and leaf inference recur with every search iteration, so their latency reduces $N(T)$ (Eq.~\eqref{eq:cost}).}
\label{fig:pipeline}
\end{figure*}
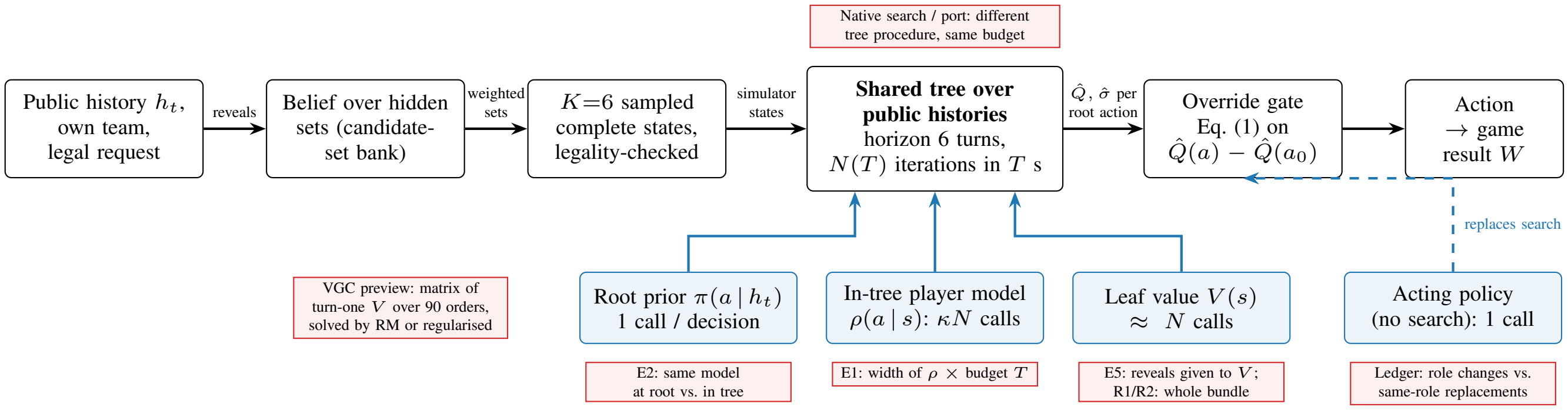

\textbf{Overview.} The input at each decision is the public battle history, the agent's own team and the server's request of legal actions. The agent (i)~maintains a belief over the opponent's hidden configurations, (ii)~samples complete states from it, (iii)~searches a shared tree over public histories for a fixed wall-clock time, using learned models in up to three roles, and (iv)~returns an action after an override test. The measured output is the game result. Fig.~\ref{fig:pipeline} shows the stages and where each experiment intervenes.

\begin{figure*}[!t]
    \centering
    \includegraphics[width=0.95\textwidth]{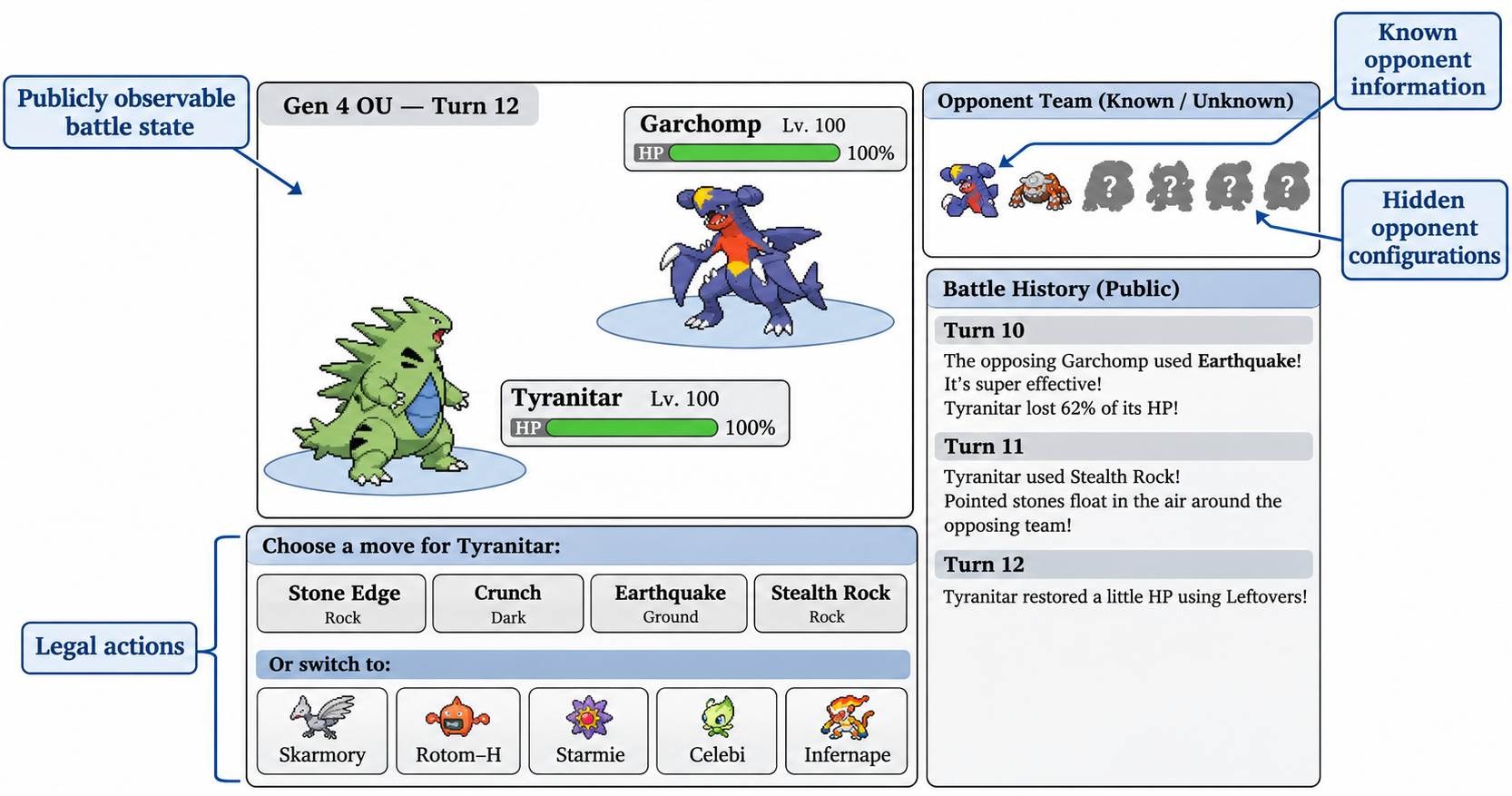}
    \caption{Illustrative reconstruction of a competitive
    Pok\'emon singles battle environment, showing publicly
    observable information, legal actions, and hidden
    opponent configurations. The illustration is not an
    experimental battle screenshot.}
    \label{fig:battle_environment}
\end{figure*}

Competitive Pok\'emon presents a partially observable
decision-making environment in which the agent must select
an action without access to the opponent's complete team
configuration. As illustrated in Fig.~\ref{fig:battle_environment},
the publicly observable information includes the active
Pok\'emon, their health points, revealed opponent species,
and previous battle events. The agent can select a legal
move or switch to another member of its team. However,
unrevealed opponent species, moves, items, abilities,
and other configuration details introduce uncertainty
that motivates belief-based search.

\textbf{Belief and sampling.} For each species a bank of candidate configurations (moves, item, ability, stat spread, Terastallization type) is built from public usage statistics and analysis sets. The belief keeps candidates consistent with every reveal and weights them by usage. At each decision $K=6$ complete opponent configurations are sampled and combined with the public field; samples whose implied legal actions contradict the agent's real request are rejected. Sampled states are hypotheses, not access to the opponent's private state.

\textbf{Search.} One tree keyed on the public observation history is shared by all samples, as in information-set MCTS~\cite{ismcts}, and searched to a horizon of six turns in a fork of the poke-engine simulator~\cite{pokeengine}. At the root, PUCT selection~\cite{rosin11} uses the prior $\pi$. Below the root, $\rho$ samples both players' later moves and forced replacements, so deeper nodes average sampled continuations rather than optimise them. Leaves are scored by $V$ or a hand-written evaluation. Search runs single-threaded until the budget $T$ is spent.

\textbf{Override gate.} Let $a_0$ be the prior's most probable action, $\hat Q(a)$ the mean simulated return of root action $a$, and $\hat\sigma_a$ its standard error. The agent plays $a\neq a_0$ only if
\begin{equation}
\hat Q(a)-\hat Q(a_0)\;\ge\;\max\!\big(\delta,\; z\,(\hat\sigma_a^2+\hat\sigma_{a_0}^2)^{1/2}\big),
\label{eq:gate}
\end{equation}
with $\delta=0.02$ and $z=1.28$. The gate lets the search absorb a weak prior, which matters for interpreting role effects.

\textbf{Learned models.} $\rho$ scores each legal action with a two-layer MLP over 34 state and 33 action features followed by a softmax over candidates; the Gen~4 models were trained on 5,131,441 human decisions from public replays and evaluated on 293,604 held-out decisions. $V$ is a small MLP trained to predict the winner from replay positions. $\pi$ is a PPO-trained self-play policy~\cite{ppo} in Ubers and equals $\rho$ or a heuristic elsewhere. A separate opponent model with $\rho$'s features can draw the opponent's first simulated move.

\textbf{Placement-aware cost.} With simulator time $t_{\mathrm{sim}}$ per iteration, per-call latencies $c_\rho$, $c_V$ and root cost $c_{\mathrm{root}}$, the iteration count is approximately
\begin{equation}
N(T)\approx \frac{T-c_{\mathrm{root}}}{t_{\mathrm{sim}}+\kappa c_\rho + c_V},
\label{eq:cost}
\end{equation}
where $\kappa$ is the number of in-tree calls per iteration. Replacing model $m$ by $m'$ in role $r$ changes win rate by
\begin{multline}
\Delta W=\underbrace{W(m',r,N)-W(m,r,N)}_{\text{quality at fixed search}}\\
+\underbrace{W(m',r,N')-W(m',r,N)}_{\text{latency}},
\label{eq:decomp}
\end{multline}
This is an identity, not a theorem. It predicts that a root prior transfers quality almost free of search cost, that an in-tree model must buy its accuracy with iterations, and that the quality term depends on the role, so a role-independent offline metric need not predict its sign.

\textbf{Doubles team preview.} In VGC doubles each player selects four of six Pok\'emon and two leads, giving $\binom{6}{4}\binom{4}{2}=90$ orders. The preview planner restricts menus to the top 24 own and 12 opponent orders using a bring model, fills each cell $A_{ij}$ with the turn-one leaf value averaged over sampled states, and solves the zero-sum matrix by regret matching~\cite{hart00}. A regularised alternative solves $\max_x\min_y x^\top A y-\tau\,\mathrm{KL}(x\|p)+\tau\,\mathrm{KL}(y\|q)$ with $\tau=0.1$, a quantal-response-style anchored solution~\cite{mckelvey95}.

\section{Evaluation Design}

Table~\ref{tab:plan} states what each analysis tests and what its outcome can establish. We distinguish four evidence levels: \emph{pre-specified} experiments whose design and primary analysis were fixed before play (E1, E2, R1/R2, X1, the preview factorial); a \emph{scoring audit} on held-out replays (E5); a \emph{retrospective ledger} of development comparisons; and \emph{development case studies} whose stopping was informed by results (native search, search port, bundled preview).

\begin{table*}[t]
\caption{Evaluation plan. Win rates count opponent forfeits as wins and half the draws.}
\label{tab:plan}
\centering\footnotesize
\setlength{\tabcolsep}{3pt}
\begin{tabular}{@{}p{3.3cm}p{3.6cm}p{3.2cm}p{4.6cm}p{2.2cm}@{}}
\toprule
Question & Experiment or analysis & Comparison & Metric; what the outcome would establish & Status\\
\midrule
\raggedright Is the agent a credible testbed? & Seven Gen~9 public ladders; local matches & Top-500 thresholds; Metamon Kakuna; Foul Play & Performance rating (opponent-clustered CI); side-swapped win rate & Observational / pre-set matches\\\addlinespace[2pt]
RQ1: Does offline accuracy predict strength? & 34-row model-intervention ledger; E1 width factor & Same-role replacement vs.\ control; widths 64--512 & Win-rate difference (Newcombe); width terms given iterations (team-clustered) & Retrospective; pre-specified\\\addlinespace[2pt]
RQ2: Does placement change strength? & E2 $2\times2$: root prior $\times$ in-tree model & Scripted/hand-made vs.\ learned in each role & Main effects at unchanged or reduced search size & Pre-specified\\\addlinespace[2pt]
RQ3: What does the offline advantage measure? & R1/R2 replication; E5 replay scoring & Interim vs.\ target bundle; hindsight vs.\ decision-time reveals & Win-rate gap at similar search size; AUC change under restricted information & Pre-specified; audit\\\addlinespace[2pt]
RQ4: Does more search work predict strength? & E1 budget factor; X1 decision probe; native-search and port trials & 0.5--6 s budgets; seeds; procedures & Logit slope per doubling of iterations; decision agreement; win rate vs.\ counted work & Pre-specified; case studies\\\addlinespace[2pt]
RQ5: Can a better solver fix a payoff model? & Reserve-invariance test; preview factorial; matrix perturbation & Leaf vs.\ search payoffs $\times$ RM vs.\ regularised & Reserve-only cell change; set win rate (cluster bootstrap); added regret & Pre-specified; diagnostic\\
\bottomrule
\end{tabular}
\end{table*}

\textbf{Controlled arenas.} E1, E2 and R1/R2 were played in Generation~4 OU on a local Showdown server~\cite{showdown} at 3~s per move unless stated. The learner pilots one fixed team against 193 opponent teams reconstructed from high-rated public games, tournaments and sample teams; the opponent is a frozen configuration of the same agent family. Every arm requests two games per opponent team with the challenger alternated, and arms are interleaved within team slices. Agent seeds follow the cells; battle randomness was not seeded, so games are not paired across arms. A game exceeding 900~s of wall-clock time was excluded, as specified. Of 8,492 requested games, 8,458 completed, including four draws.

E1 crosses in-tree widths 64, 128, 256 and 512 (held-out top-1 accuracy 57.0, 57.5, 57.8 and 58.0\% on 293,604 decisions; one training seed each) with budgets of 0.5, 1, 3 and 6~s, holding the root prior, leaf and opponent models fixed. Its primary model, fixed before play, is
\begin{equation}
\operatorname{logit}\mathbb{E}[Y_g]=\alpha+\beta\log_2 I_g+\gamma_{w(g)},
\label{eq:e1}
\end{equation}
where $Y_g$ is the score of game $g$, $I_g$ its median iterations per searched decision and $\gamma$ a width effect, with standard errors clustered by opponent team. Because $I_g$ depends on the game's positions, $\beta$ is an association with realised work under a randomised budget, not a pure causal effect of iterations. E2 crosses root prior (scripted or learned) with in-tree model (hand-made or learned) using the 128-wide model. R1/R2 replay the original Gen~4 bundle comparison.

\textbf{Ledger.} The archived development record contains 50 local-arena comparisons in ten formats. We report every model intervention: 12 role changes, 16 same-role replacements and 6 acting-policy training comparisons (23 with per-arm counts, 23,318 games). The inclusion rule depends on what changed, not on the outcome.

\textbf{Resources.} Each player used one CPU core. E1 and E2 used 1,225 core-hours on AMD EPYC 9634 nodes; training the four E1 behaviour models used one NVIDIA L40S GPU for one hour. Iteration counts are implementation-specific work units and are reported as medians per searched decision.

\textbf{Statistics.} Arm intervals are Wilson~\cite{wilson27}; independent differences use Newcombe~\cite{newcombe98}; regression terms use team-clustered standard errors, converted to points by the delta method at the pooled rate; preview contrasts use a percentile bootstrap over ten opponent-team-by-assignment clusters. Ledger intervals treat games as independent and are not adjusted for multiplicity; we treat them as descriptive. Analyses introduced after inspecting results are labelled exploratory.

\section{Results}

\subsection{The agent is competitive but not dominant}
\label{sec:ladder}

Per-tier versions of the agent played 3,326 autonomous rated games on the public Gen~9 singles ladders between 15 and 20 October 2026 and won 65.7\% (Table~\ref{tab:ladder}). The highest rating in the logged games exceeded each tier's top-500 threshold and would have ranked 7th to 350th. Peaks are selected maxima, however: a constant-strength simulation at each tier's fitted level places every logged peak within its central 90\% range. The sustained performance rating exceeds the top-500 threshold in LC, NU and PU, and falls below it in UU, Ubers, RU and OU.

In 250 side-swapped team pairs on a local server, the Gen~9 OU version won 244 of 500 games against Metamon's Kakuna model~\cite{metamon} (48.8\%, [44.4, 53.2]) and lost to single-core Foul Play~\cite{foulplay}: 44.7\% [40.8, 48.7] at Foul Play's default setting and 43.1\% [39.0, 47.4] at matched decision time. The agent is therefore a realistic testbed: strong enough that its component choices matter, and not so strong that its losses are artefacts of a weak baseline.

\begin{table}[t]
\caption{Ladder context: every logged autonomous game, 15--20 Oct.\ 2026. Perf.: rating that equates expected and observed wins, 95\% CI clustered by opponent. \#500: Elo of the 500th leaderboard row in a saved capture. Peak: highest logged rating (rank it would have had).}
\label{tab:ladder}
\centering\scriptsize
\setlength{\tabcolsep}{3pt}
\begin{tabular}{@{}lrlllr@{}}
\toprule
Tier & Games & Win \% [95\%] & Perf.\ [95\%] & \#500 & Peak (rank)\\
\midrule
UU & 815 & 66.4 [63.1, 69.5] & 1413 [1381, 1446] & 1451 & 1593 (7)\\
LC & 434 & 70.7 [66.3, 74.8] & \textbf{1334} [1292, 1379] & 1216 & 1477 (37)\\
Ubers & 207 & 67.1 [60.5, 73.2] & 1410 [1358, 1468] & 1500 & 1505 (280)\\
NU & 486 & 72.8 [68.7, 76.6] & \textbf{1362} [1324, 1406] & 1265 & 1465 (82)\\
RU & 510 & 64.9 [60.7, 68.9] & 1345 [1306, 1384] & 1360 & 1512 (28)\\
PU & 474 & 66.2 [61.9, 70.4] & \textbf{1332} [1296, 1370] & 1288 & 1488 (67)\\
OU & 400 & 49.8 [44.9, 54.6] & 1509 [1469, 1546] & 1630 & 1664 (350)\\
\bottomrule
\end{tabular}\\[2pt]
\parbox{\columnwidth}{\scriptsize Bold: sustained level above the threshold. Ratings are comparable only within a tier.}
\end{table}

\subsection{RQ1: Offline accuracy did not predict strength}
\label{sec:accuracy}

\textbf{Ledger.} Table~\ref{tab:ledger} groups all model interventions by what changed. Of 16 same-role replacements, 14 intervals include zero and the two detectable effects are losses. Models trained on the target format raised Gen~5 move accuracy by 2.2 points and leaf AUC from 0.725 to 0.763, yet moved win rate by +0.7\pp{} [$-5.9$, +7.2]. Five times more RU training data raised accuracy by 0.9 points and moved win rate by +0.6\pp{} [$-1.5$, +2.7] over 2,160 games. A Gen~5 opponent model whose top-1 accuracy rose from 22.4\% to 41.8\% lost 9.0\pp{} [$-15.5$, $-2.4$] at similar search size (median 29.4k versus 27.9k iterations). The Gen~4 bundle, better on every offline metric, lost 24.9\pp{} (Section~\ref{sec:hindsight}).

The acting-policy training group qualifies this result: four of six comparisons were gains (+12.5, +8.1, +7.5, +8.0\pp). Training can improve play. What did not transfer in this record were replacements selected by offline metrics for an unchanged role.

\begin{table}[t]
\caption{All 34 recorded model interventions. Gain/loss: descriptive 95\% interval excludes zero.}
\label{tab:ledger}
\centering\scriptsize
\begin{tabular}{@{}lrrrrr@{}}
\toprule
Group & Rows & With counts & Gain & Loss & Incl.\ 0\\
\midrule
Model role changed & 12 & 7 & 4 & 6 & 2\\
Same-role replacement & 16 & 15 & 0 & 2 & 14\\
Acting-policy training & 6 & 1 & 4 & 1 & 1\\
\bottomrule
\end{tabular}
\end{table}

\textbf{E1 width.} Wider in-tree models were more accurate (top-1 57.0$\to$58.0\%, log-loss 1.119$\to$1.092) and slower: at each budget, widths 128, 256 and 512 ran 0.86--0.88, 0.41--0.42 and 0.17--0.18 times the iterations of width 64. Pooled win rates were 32.6, 33.8, 32.7 and 33.4\%. Controlling for iterations, the width terms relative to 64 were +1.3 [$-1.6$, +4.3], +0.9 [$-2.4$, +4.1] and +2.3\pp{} [$-1.2$, +5.9] (joint Wald $\chi^2_3=1.84$, $p=0.61$). Neither the accuracy gain nor the up-to-sixfold loss of iterations produced a detectable effect. This does not establish equivalence; the experiment resolves differences of roughly 3--4 points.

\subsection{RQ2: Placement changed strength}
\label{sec:placement}

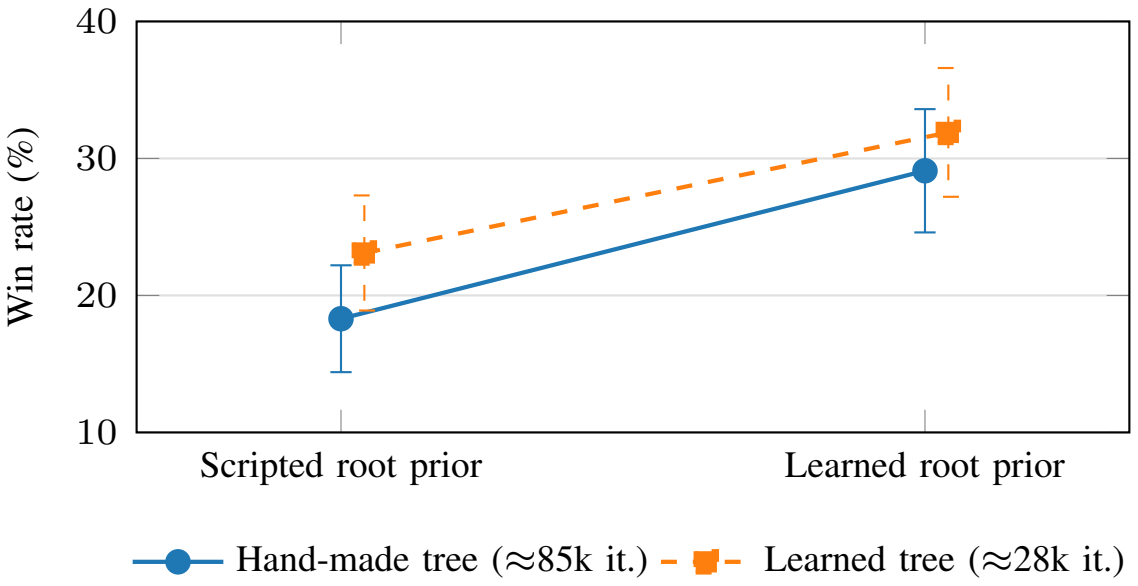
\begin{figure}[t]
\centering
\begin{tikzpicture}
\begin{axis}[width=0.92\columnwidth, height=4.3cm, ymin=10, ymax=40, xmin=-0.35, xmax=1.35,
  xtick={0,1}, xticklabels={Scripted root prior, Learned root prior}, ylabel={Win rate (\%)},
  tick label style={font=\scriptsize}, label style={font=\scriptsize}, ymajorgrids, grid style={gray!25},
  legend style={font=\scriptsize, at={(0.5,-0.22)}, anchor=north, draw=none, fill=none}, legend columns=2, legend cell align=left]
\addplot[cA, thick, mark=*, error bars/.cd, y dir=both, y explicit] coordinates {(0,18.3) +- (0,3.9) (1,29.1) +- (0,4.5)};
\addplot[cD, thick, dashed, mark=square*, error bars/.cd, y dir=both, y explicit] coordinates {(0.04,23.1) +- (0,4.2) (1.04,31.9) +- (0,4.7)};
\legend{Hand-made tree (${\approx}$85k it.), Learned tree (${\approx}$28k it.)}
\end{axis}
\end{tikzpicture}
\caption{E2 placement (Gen~4 OU, 3~s, 386 games requested per arm). Moving the learned model to the root raises win rate with either tree policy and leaves search size unchanged; using it in the tree helps less and costs two thirds of the iterations. Bars: approximate Wilson 95\% intervals; legend gives approximate median iterations per decision.}
\label{fig:e2}
\end{figure}

\textbf{E2.} The same 128-wide behaviour model was placed at the root, in the tree, both or neither (Fig.~\ref{fig:e2}). As root prior it added 9.8\pp{} [+5.4, +14.1] (main effect) with search size unchanged (85.2k versus 85.6k median iterations), as Eq.~\eqref{eq:decomp} predicts for a one-call role. Inside the tree it added 3.8\pp{} [$-0.6$, +8.1] while reducing iterations to a third (28.1k). The interaction was small (logit $-0.16$ [$-0.60$, +0.28]).

\textbf{Role effects in the ledger.} Ten of 12 role comparisons had intervals excluding zero, against 2 of 16 same-role replacements. A human-trained behaviour model added 6.2\pp{} [+2.3, +10.3] as the root prior of an LC search (87.1 to 93.3\%) at unchanged decision time (2.94 versus 2.93~s). A behaviour-cloned acting policy (56.0\% top-1 on human moves) won 8.3\pp{} [$-12.7$, $-3.9$] less than a self-play policy, both without search. A prior fine-tuned toward human play cost 10.4\pp{} when acting alone but only 0.7\pp{} [$-7.5$, +6.1] as the search's prior, consistent with the gate in Eq.~\eqref{eq:gate} overruling its weaker suggestions. Learned outcome predictors of 2M, 4M and 8M parameters lowered win rate by 10.0, 8.0 and 7.7\pp{} as leaf evaluators relative to a hand-written evaluation, with no ordering by size. A leaf is queried on positions generated under sampled beliefs, not on the replay positions on which its AUC was measured.

\subsection{RQ3: The offline advantage was largely hindsight}
\label{sec:hindsight}

The Gen~4 target bundle exceeded the interim bundle on every selection metric (move top-1 57.8 versus 56.3\%; leaf AUC 0.722 versus 0.561; opponent-model top-1 44.9 versus 34.2\%) and originally lost 24.9\pp{} [$-32.3$, $-17.0$]. Its 256-wide behaviour model ran 0.45 times the iterations, suggesting a latency explanation. The replication weakens it. R1 and R2 reproduced the loss ($-28.0$\pp{} [$-34.5$, $-21.1$]); an E1 arm with the target leaf and opponent models and a 128-wide behaviour model searched 26.1k iterations, close to the interim control's 27.3k, and still scored 23.5\pp{} less [$-30.2$, $-16.6$].

E5 explains part of why selection favoured the bundle. Scored on 300 held-out replays (16,438 positions), the target leaf reached AUC 0.6451 when given species and moves revealed anywhere in the game, 0.5718 when species were limited to decision-time reveals, and 0.5713 with decision-time species and moves. The interim leaf scored 0.5236, 0.5546 and 0.5526. The target's advantage fell from 0.1215 to 0.0187, and its decision-time log-loss (0.7544) was worse than a constant predictor (0.6931). The training data revealed a Pok\'emon's identity from the whole game; the search never has that information. The audit demonstrates inflation of the selection metric; it does not isolate the cause of the arena loss, because the bundle also changed the opponent model and root-prior training.

\begin{figure*}[!t]
    \centering
    \includegraphics[width=\textwidth]{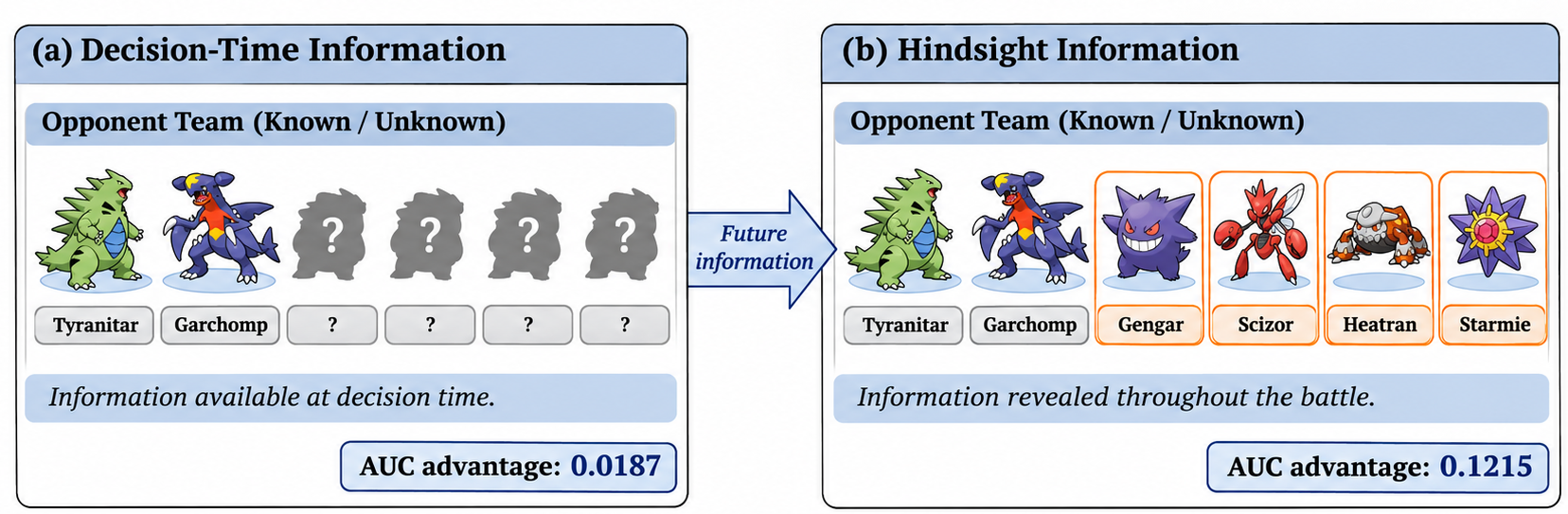}
    \caption{Illustration of hindsight information leakage
    in competitive Pok\'emon. (a) Information available at
    the current decision point. (b) Additional information
    revealed throughout the completed battle. The Pok\'emon
    lineup is hypothetical, whereas the reported AUC
    advantages are obtained from the E5 replay audit.}
    \label{fig:hindsight_information}
\end{figure*}

Figure~\ref{fig:hindsight_information} illustrates the
distinction between decision-time and hindsight information
using a hypothetical opponent team. At a given decision
point, only previously revealed species and moves are
available to the agent. In contrast, hindsight-based
evaluation incorporates additional information revealed
during subsequent turns. This difference inflates the
apparent advantage of the newer leaf evaluator, increasing
its AUC advantage over the interim evaluator from
0.0187 under decision-time information to 0.1215 under
hindsight information. This illustrates why offline
evaluation should respect the information constraints
encountered during deployment.

\subsection{RQ4: Search work was a weak predictor of strength}
\label{sec:budget}

\begin{figure}[!t]
\centering
\begin{tikzpicture}
\begin{axis}[width=0.95\columnwidth, height=4.6cm, xmode=log, xmin=500, xmax=1e5,
  ymin=26, ymax=40, xlabel={Median iterations per searched decision (log)}, ylabel={Win rate (\%)},
  tick label style={font=\scriptsize}, label style={font=\scriptsize}, ymajorgrids, grid style={gray!25},
  legend style={font=\scriptsize, at={(0.5,1.03)}, anchor=south, draw=none, fill=none}, legend columns=4]
\addplot[cA, thick, mark=*] coordinates {(4319,31.9) (9487,35.5) (29823,33.4) (60767,29.5)};
\addplot[cD, thick, mark=square*] coordinates {(3807,36.1) (8143,32.4) (26111,34.0) (52487,32.6)};
\addplot[cC, thick, mark=triangle*] coordinates {(1791,31.9) (3887,35.8) (12543,31.6) (25311,31.5)};
\addplot[cB, thick, mark=diamond*] coordinates {(751,30.3) (1583,30.6) (5183,37.3) (10655,35.4)};
\legend{width 64, width 128, width 256, width 512}
\end{axis}
\end{tikzpicture}
\caption{E1: win rate against realised search work in the 16 cells (Gen~4 OU, about 386 games per cell). Lines join the 0.5, 1, 3 and 6~s budgets of one in-tree width. An 80-fold range of iterations produces no consistent trend; the team-clustered slope is +0.59\pp{} per doubling [$-0.16$, +1.34]. Cell Wilson intervals are about $\pm$4.6\pp{} and are omitted for legibility.}
\label{fig:e1}
\end{figure}
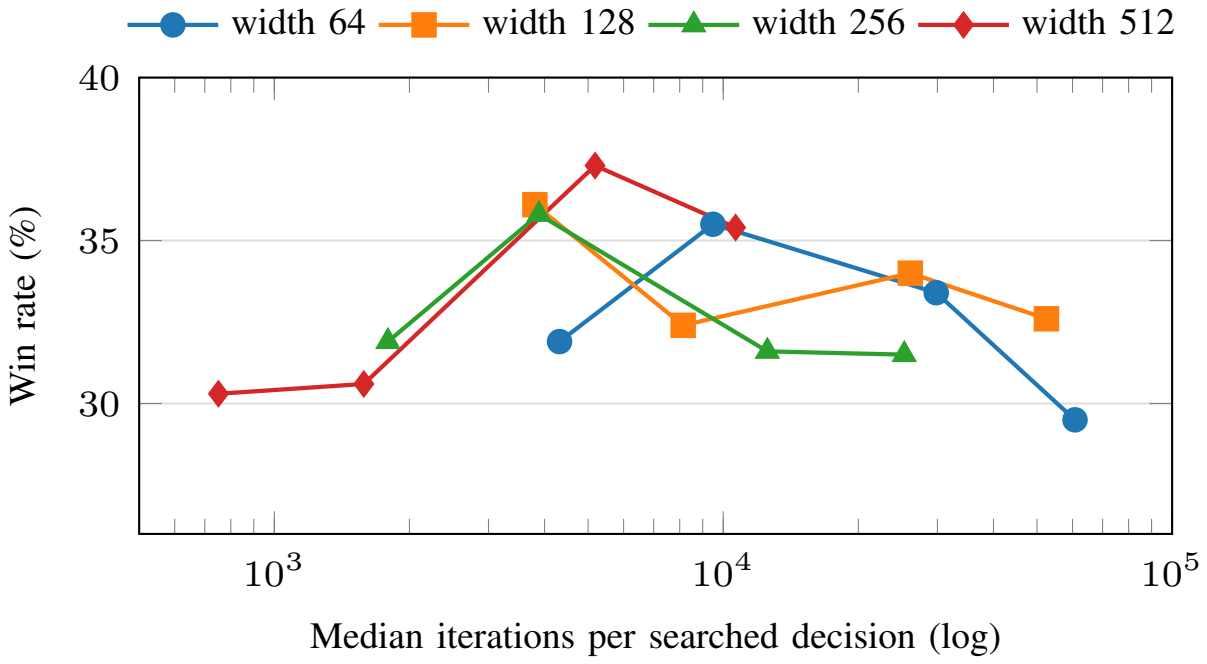

\textbf{Within one procedure.} Across the 16 E1 cells, median iterations per decision rose from 751 to 60,767 while win rates ranged from 29.5 to 37.3\% (Fig.~\ref{fig:e1}). The pre-specified slope was $\hat\beta=0.0267$ logit per doubling [$-0.0073$, 0.0607] over 6,148 games, a local +0.59\pp{} [$-0.16$, +1.34] at the pooled rate. This result does not resolve whether more iterations help; it bounds the local benefit to at most about 1.3 points per doubling in this range. It also explains the E1 width result: when a doubling of search is worth under about 1.3 points, losing most of the iterations need not produce a measurable loss. Unfinished games concentrated at 6~s (27 of 1,544), which removes long games from that budget.

\begin{figure*}[!t]
    \centering
    \includegraphics[width=0.80\textwidth]
    {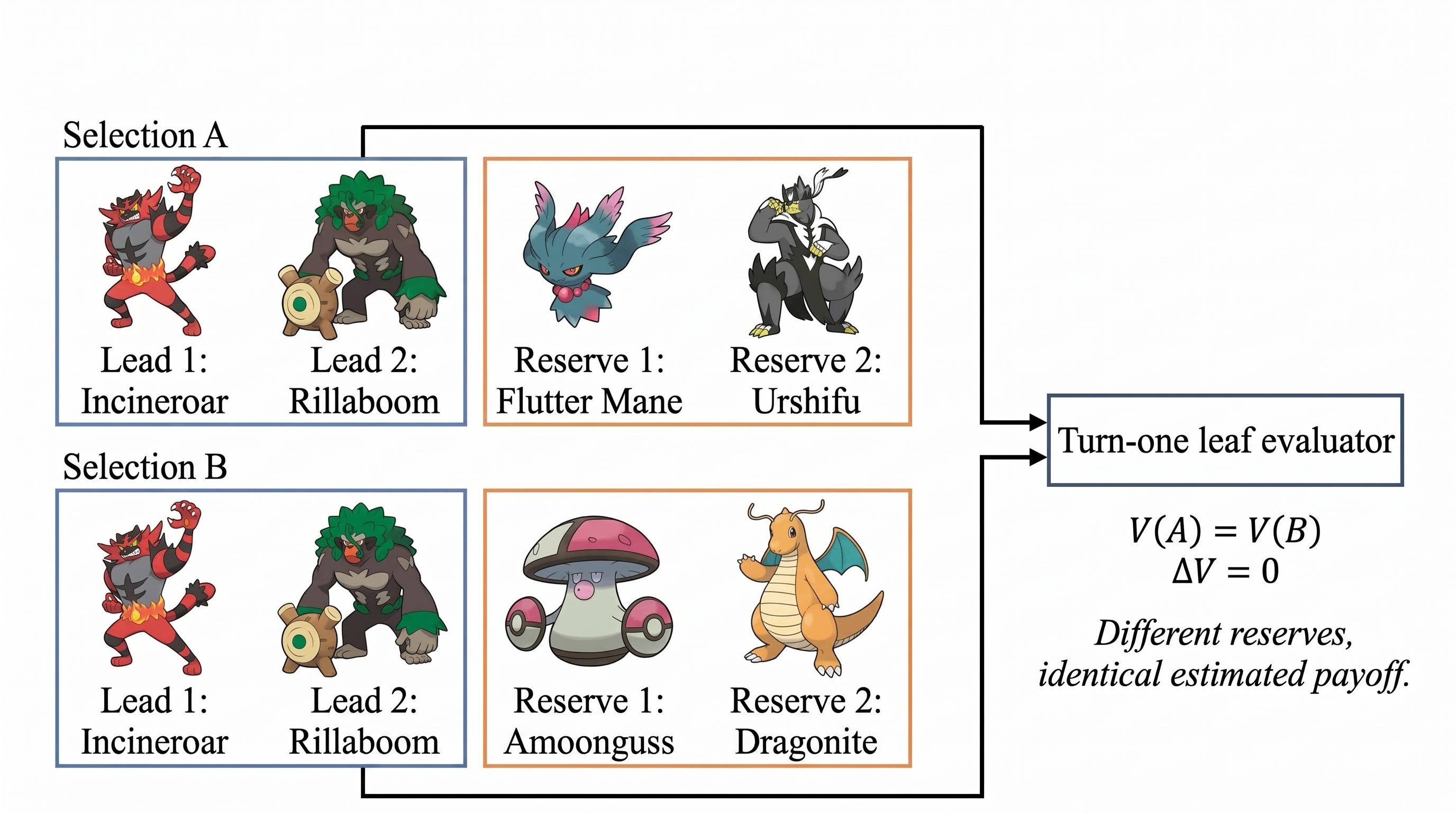}
    \caption{Illustration of reserve invariance in
    competitive Pok\'emon VGC doubles team selection.
    Two hypothetical selections with identical leads
    but different reserves receive identical estimated
    turn-one payoffs because reserve information is
    excluded from the leaf evaluator.}
    \label{fig:reserve_invariance}
\end{figure*}

An exploratory analysis of the 31 opponent teams whose replays did not overlap the models' training split (162 of 193 did) gave a larger slope, +0.107 logit [+0.012, +0.202], or +2.2\pp{} per doubling. The subgroup is small, not randomised by overlap and part of the full sample; it suggests that the benefit of search may depend on matchup familiarity, and requires fresh teams to confirm.

\textbf{Decisions.} X1 re-searched 400 real UU decisions at five budgets with three seeds. Agreement with the modal 6~s action rose from 66.8\% [62.8, 71.0] at 0.25~s to 88.3\% at 3~s, while the 6~s search agreed with itself across seeds 88.7\% of the time. Longer search stabilises choices; this measures consistency, not quality.

\textbf{Across procedures.} In a development trial in Ubers, replacing the reference search with the engine's native search raised mean recorded iterations from 473 to 645,483 (learned leaf) and 914,507 (built-in leaf), yet win rate fell from 91.1\% to 84.1\% ($-7.0$\pp{} [$-11.7$, $-2.4$]) and 85.4\% ($-5.7$\pp). The procedures differ in tree sharing, selection, continuation policy, horizon, chance handling and the meaning of an iteration; ordering them by their counters orders their results incorrectly, but the trial cannot identify which change caused the loss. A later port of the reference-style search to the engine scored +3.8\pp{} [+0.5, +7.1] at 10.4 times the iterations, but only 76.6\% of its games completed and the interval includes zero after Bonferroni correction over seven historical comparisons ([$-0.7$, +8.4]).

\subsection{RQ5: Solving the wrong game accurately}
\label{sec:preview}

The doubles preview planner shows the same pattern at the level of strategic planning. Fresh evaluation of 193 recorded previews over the full 90-order menu found that changing only the reserves changed the leaf payoff by exactly zero in every case, including all 772 sampled-state appearances before averaging; changing only the leads produced a median absolute cell change of 0.0695 (interquartile range 0.031--0.119). The turn-one evaluator does not represent reserves, so the solver cannot rank complete selections, however accurately it solves. The matrices were also close to additive (mean additive fit 0.88--0.90), so a pure solution can rest on an arbitrarily small row advantage; 12 of 97 sanity previews placed more than 0.95 probability on one complete order.

A historical replacement that bundled search payoffs, prior-regularised solving and match-history reweighting won 6 of 20 best-of-three sets against the original. The pre-specified $2\times2$ follow-up (four complete replicates, 320 sets) won 40, 43, 37 and 41 of 80 sets for leaf/RM, search/RM, leaf/regularised and search/regularised against a fixed leaf/RM reference. The search-payoff contrast was +4.4\pp{} [$-6.3$, +15.6], the regularisation contrast $-3.1$\pp{} [$-11.3$, +6.3] and the interaction +1.3\pp{} [$-15.0$, +18.8]: no clear effect and no evidence of equivalence. In a perturbation analysis of the recorded matrices, small noise increased concentration by breaking ties; regularisation reduced added regret but had higher regret on the unperturbed matrix at every tested scale. PokaiTrainer avoids this failure with a selection-indexed value head~\cite{pokaitrainer}; our case shows the cost of omitting it.

The underlying limitation is illustrated in
Fig.~\ref{fig:reserve_invariance}, where two hypothetical
team selections contain identical lead Pok\'emon but
different reserves. Because the turn-one leaf evaluator
does not represent reserve Pok\'emon, both selections
receive the same estimated payoff when the opponent
selection and other evaluated state features are held
constant. Consequently, the equilibrium solver cannot
distinguish these selections on the basis of their
estimated payoffs, regardless of its numerical accuracy.
This demonstrates that the representational limitations
of a payoff model cannot be resolved solely by improving
the solver.

\section{Discussion}

\textbf{What was learned.} In this agent, three common development signals failed to predict strength: held-out accuracy of a same-role replacement, the iteration counter, and the precision of an equilibrium solve. The signal that did predict a gain was structural: placing a model where its cost is paid once and where the override gate can correct it. This extends Gelly and Silver's observation~\cite{gelly07} from rollout policies in Go to a time-budgeted, imperfect-information agent with several learned roles, and it adds a mechanism that perfect-information studies cannot show: selection metrics computed with hindsight reveals.

\textbf{Supported explanations and hypotheses.} The root-prior gain at unchanged iterations is directly supported by E2. The small budget slope is supported by E1 and explains why large latency costs were not detectable. Hindsight inflation of the selection metric is demonstrated by E5; that it \emph{caused} the arena loss remains a hypothesis, as does the distribution-shift explanation for weak learned leaves. For native search, a changed continuation model and differently calibrated gate inputs (16.3\% versus 24--27\% of decisions overruled) are candidate explanations, not tested ones.

\textbf{Where this is useful.} Practitioners building search agents for timed games can (i)~test a model in its deployed role and budget before adopting it; (ii)~compute offline metrics only from information available at decision time; (iii)~report iteration counts as descriptions of a procedure, not as strength; and (iv)~run input-control tests, such as changing only the reserves, before trusting an equilibrium solve. These are recommendations from one case, not evaluated interventions on development practice.

\textbf{Limitations and their consequences.} The controlled experiments use one format (Gen~4 OU), one learner team and an opponent from the same agent family; strength against human or unrelated agents may respond differently, so the magnitudes should not be transferred to the ladder. E1 and the replication arms hold the target bundle's leaf and opponent models fixed, so budget and width effects are measured in a configuration that loses to the interim bundle. Most opponent teams overlap the training split, which the exploratory subgroup suggests can shrink the budget slope. Width is a joint accuracy-and-latency intervention with one training seed, so it does not isolate accuracy. The ledger is retrospective, spans formats and dates, has 11 rows with only source intervals, and is not adjusted for multiplicity; it supports the pattern of role versus replacement, not individual effect sizes. The development trials stopped after seeing results or ran incomplete. Ladder opponents were uncontrolled, stop rules were not pre-specified, and the sustained rating assumes accurate opponent ratings. Simulator agreement with the reference was measured separately for nine formats (97.9--99.6\% strict one-turn agreement on fresh positions) but not for Gen~4 OU.

\textbf{Ethics.} Ladder games were played under the server's rated-play rules at a fixed time per move, before its bot-registration requirement took effect. The agent kept sets revealed by opponents in earlier public games, keyed by username; analyses used salted hashes, and no usernames, battle identifiers or replays are released.

\section{Conclusion}

A learned model's value to a search agent depends on where the search uses it and on the information it is evaluated with. In a competitive Pok\'emon agent that reached top-500 ladder peaks, the same behaviour model added 9.8 points as a root prior and an uncertain 3.8 points inside the tree; offline-selected replacements never produced a detectable gain; a large replicated loss came from a bundle whose offline advantage was mostly hindsight; and an 80-fold range of search work moved win rate by an uncertain fraction of a point per doubling. Evaluate components in their deployed role, at the deployed budget, with decision-time information.

\balance

\end{document}